\documentclass[10pt,twocolumn,letterpaper]{article}

\usepackage[pagenumbers]{cvpr} 

\usepackage{multirow}
\usepackage{tabularx}
\newcolumntype{C}{>{\centering\arraybackslash}X}
\newcolumntype{L}{>{\raggedright\arraybackslash}X}
\usepackage{xspace}
\usepackage{colortbl}
\usepackage{stfloats}
\AtEndPreamble{%
  \crefname{figure}{Fig.}{Figs.}%
  \Crefname{figure}{Fig.}{Figs.}%
  \crefname{table}{Tab.}{Tabs.}%
  \Crefname{table}{Tab.}{Tabs.}%
}

\makeatletter
\@ifundefined{IfFormatAtLeastTF}{}{%
  \IfFormatAtLeastTF{2025-06-01}{%
    \RemoveFromHook{build/column/before}[lineno]%
    \AddToHook{build/column/after}{%
      \setbox\@outputbox \vbox to\ht\@outputbox{%
        \boxmaxdepth \@maxdepth
        \protected@write\@auxout{}{%
          \string\def\string\@LN@column{\if@firstcolumn1\else2\fi}%
        }%
        \unvbox\@outputbox
      }%
    }%
  }{}%
}
\makeatother

\newcommand{\best}[1]{\textcolor{red}{\textbf{#1}}}
\newcommand{\second}[1]{\textcolor{blue}{\textbf{#1}}}
\newcommand{\mb}{\mathbf{M}_{B}}
\newcommand{\mfull}{\mathbf{M}_{\mathrm{full}}}
\newcommand{\mzoom}{\mathbf{M}_{\mathrm{zoom}}}
\newcommand{\mstar}{\mathbf{M}^{\star}}
\newcommand{\xb}{\mathbf{S}_{B}}
\newcommand{\xstar}{\mathbf{S}^{\star}}
\newcommand{\eq}{\mathbf{e}_{Q}}
\newcommand{\Ms}{\mathbf{M}_{s}}
\newcommand{\Mm}{\mathbf{M}_{m}}
\newcommand{\Ml}{\mathbf{M}_{l}}
\newcommand{\Msin}{\mathbf{M}_{i}}
\newcommand{\Eb}{\mathbf{X}_{B}}
\newcommand{\Estar}{\mathbf{X}^{\star}}
\newcommand{\Ib}{\mathbf{I}}
\newcommand{\fsf}{f_{B}}
\newcommand{\fstar}{f_{\star}}
\newcommand{\tausf}{\tau_{B}}
\newcommand{\taustar}{\tau_{\star}}

\definecolor{ForestGreen}{RGB}{34,139,34}

\newcommand{\vqaup}[1]{\textcolor{red}{$(+#1)$}}
\newcommand{\vqadn}[1]{\textcolor{ForestGreen}{$(#1)$}}

\definecolor{cvprblue}{rgb}{0.21,0.49,0.74}
\usepackage[breaklinks,colorlinks,allcolors=cvprblue]{hyperref}

\def\paperID{12072}
\def\confName{CVPR}
\def\confYear{2027}

\title{\texorpdfstring{%
  \raisebox{-0.18\height}{\includegraphics[height=1.75em]{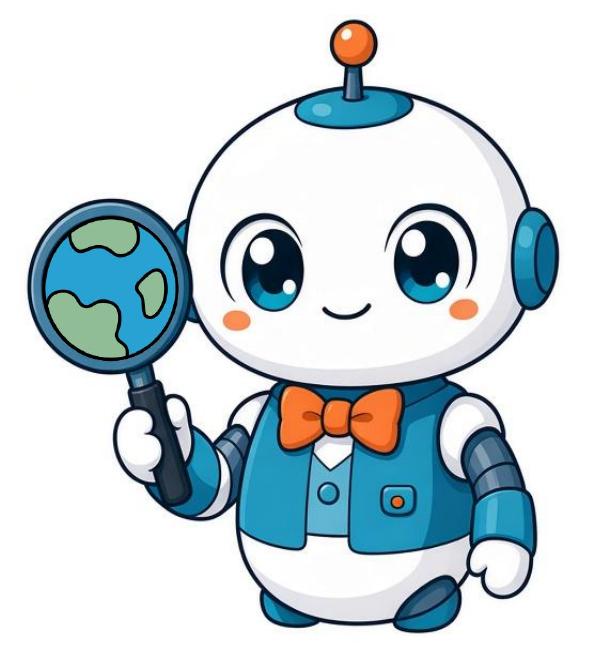}}\,%
  FFSeg: Freeze-and-Fuse for Remote Sensing Reasoning Segmentation%
}{FFSeg: Freeze-and-Fuse for Remote Sensing Reasoning Segmentation}}

\author{
Yifan Zhang$^{1,2}$,\
Haoying Zeng$^{2}$,\
Zhiguo Jiang$^{2}$,\
Gemine Vivone$^{3}$\thanks{Corresponding authors.},
Haopeng Zhang$^{1,2}$\footnotemark[\value{footnote}]\\[0.2em]
{\small
\begin{tabular}{@{}c@{}}
$^{1}$Tianmushan Laboratory, Hangzhou 311115, China\\
$^{2}$Beihang University, Beijing 100191, China\\
$^{3}$National Research Council of Italy (CNR), Tito 85050, Italy\\
\texttt{\{zhangyifann, zhanghaopeng\}@buaa.edu.cn (Y.Z., H.Z.)}
\end{tabular}}
}

\begin{document}
\maketitle
\vspace{-1.2em}

\begin{abstract}
Reasoning segmentation maps an implicit text question to a pixel mask of the intended region, and is central to remote sensing applications such as disaster response, infrastructure inspection, and land-use analysis.
Optical remote sensing scenes make this hard, with large canvases, extreme scale variation, dense small objects, and cluttered backgrounds.
A practical recipe lets a Vision--Language Model (VLM) propose geometric prompts for a Segment Anything Model (SAM), yet current pipelines typically keep only one decoded mask and overlook SAM's multi-scale hypotheses.
In this paper, we propose FFSeg, a plug-and-play module for prompt prediction methods.
First, the ScaleFuse module soft-fuses SAM's multiple outputs under question conditioning, producing a confidence map that can trust different scales in different regions.
Second, the DualLook module re-prompts a frozen geometry VLM on the full image and on a zoomed crop, and a gated SoftFuse head merges the ScaleFuse confidence with the revised branches into the final mask.
Plugged into prompt prediction methods, FFSeg lifts these hosts on the EarthReason dataset, surpassing the strongest baseline on each metric while lifting Visual Question Answering (VQA) instead of degrading it and transferring well in zero-shot evaluation on three referring remote sensing datasets.
Code is available at \url{https://github.com/zhangyifan25/FFSeg}.
\end{abstract}

\section{Introduction}
\label{sec:intro}

\begin{figure}[!htbp]
    \centering
    \includegraphics[width=1.0\linewidth]{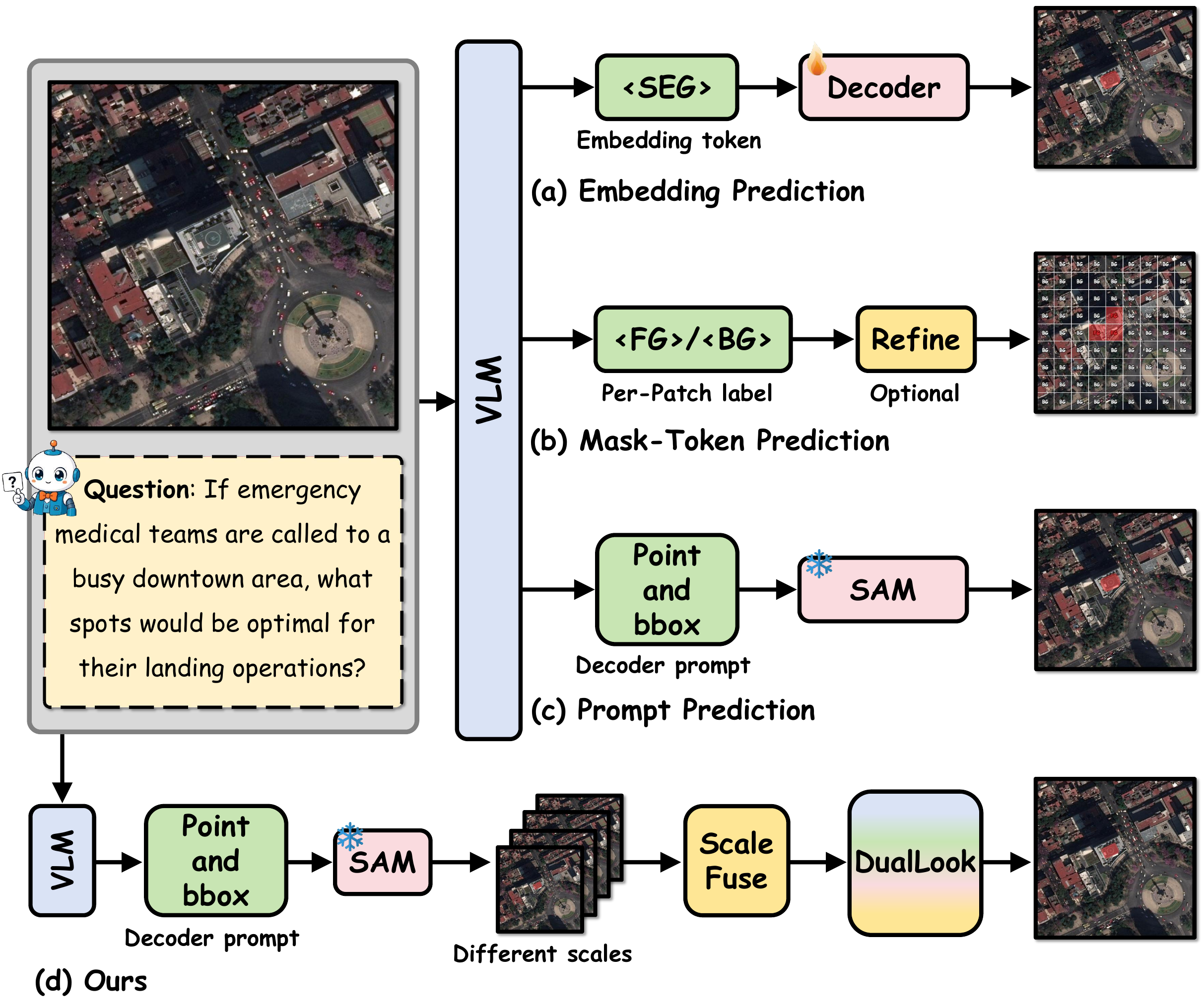}
    \caption{Reasoning segmentation paradigms.
    (a)~Embedding prediction via a \texttt{[SEG]} token and decoder.
    (b)~Mask-token prediction with discrete mask tokens.
    (c)~Prompt prediction for a frozen SAM.
    (d)~FFSeg performs multi-scale fusion with a second look on top of prompt prediction.}
\label{fig:teaser}
\end{figure}

Remote sensing applications, such as disaster response~\cite{wang2025disasterm3} and land-use analysis, increasingly require an AI assistant~\cite{guo2024remote,feng2026earth,xu2026rs} that localizes what a free-form instruction asks for in an overhead image~\cite{lai2024lisa}.
Remote sensing reasoning segmentation formalizes this need, since given an image and an implicit query, the system must return a pixel mask of the region that satisfies the intent, often relying on world knowledge and geospatial common sense rather than a closed-set category name.
For example, the question may ask where rescue teams can land, rather than directly asking to segment that helipad.
This setting is stricter than referring expression segmentation~\cite{liu2021cross,liu2023multi,jia2025entity}, where an explicit noun phrase names the target, and than Visual Question Answering (VQA)~\cite{antol2015vqa,lobry2020rsvqa}, where the deliverable is a short answer rather than a spatially precise region.

Optical Remote Sensing (RS) makes these demands sharper than in natural images~\cite{lu2025vision}.
First, RS images are much larger, and the scale of the targets varies widely, from vehicles and thin docks to kilometer-scale runways and large buildings, while dense small objects sit in cluttered or homogeneous backgrounds.
Second, an overhead RS image has almost no background, since nearly every pixel belongs to some building, road, field, or vehicle, so many candidates compete for attention at once, whereas a natural image usually centers on one salient object against a calm background.
Third, many targets look alike, such as cars and trucks, which differ mainly in the roof and are therefore hard to separate.
A usable RS assistant must therefore understand implicit language descriptions and segment accurately on complex overhead images.

Recent Vision--Language Model (VLM)~\cite{bai2025qwen3,google2025gemini,openai2025gpt41}-driven segmenters largely follow three recipes (Fig.~\ref{fig:teaser}).
\textbf{\textit{(a)~Embedding prediction paradigm}}~\cite{lai2024lisa,ren2024pixellm,rasheed2024glamm,zhang2024psalm} routes a special mask token (e.g., \texttt{[SEG]}) through a trainable decoder.
This design tightly couples language fine-tuning with mask decoding and often weakens general VQA ability, as the model learns to answer with a mask token instead of words, even when asked to count or read text.
\textbf{\textit{(b)~Mask-token prediction paradigm}}~\cite{lan2025text4seg,lan2026text4seg,wang2025himtok,liu2026better} instead emits discrete mask tokens (e.g., per-patch labels or hierarchical codes), optionally followed by refinement.
On large RS images this representation is costly and coarse, since tokens grow with resolution and thin structures smear across patch grids.
\textbf{\textit{(c)~Prompt prediction paradigm}}~\cite{liu2025segzero,liu2025visionreasoner,zhang2026think2seg} takes a different route, in which a VLM emits points or boxes for a frozen Segment Anything Model (SAM)~\cite{kirillov2023sam,ravi2024sam2,carion2026sam}.
Sparse geometry scales more gracefully to high-resolution overhead inputs, and tuning the VLM with reinforcement learning keeps its text output channel, better preserving VQA ability while still reusing a strong promptable decoder.
For remote sensing, we therefore argue that reasoning segmentation is better served by the prompt prediction paradigm, since unlike the embedding prediction paradigm it does not break the VQA ability of the original model, its masks are not as coarse as those of the mask-token prediction paradigm, and it adapts more easily to large RS images.

Yet existing methods in the prompt prediction paradigm still under-use the multiple masks that SAM already returns for one prompt.
Specifically, SAM returns three hypotheses at different scales and one default hypothesis, each with a predicted IoU score~\cite{kirillov2023sam}, but each score is a global confidence for the whole mask and cannot say where one scale is better than another.
Therefore, the remaining masks are dropped.
In overhead imagery, leaving them unused is wasteful, since a small-scale hypothesis may cover only the grandstands of a stadium and miss the field inside, while a large-scale one may spill onto adjacent look-alike roofs or roads.
PerSAM~\cite{zhang2024persam} and Matcher~\cite{liu2024matcher} use these outputs for one-shot segmentation, with fixed scalar weights or feature-based selection, but reasoning segmentation methods still keep only a default output, namely the mask that SAM returns by default, called the single-mask mode.
On the other hand, RS methods largely copy the one-look design and emit the mask after reading the image once.
This is harmful on RS images, where many targets are small or thin and a single pass leaves them with segmentation defects.
We should not rely on a single inference pass for the final result, and should instead guide the model to zoom into these questionable regions, observe them again, and correct the segmentation.

Motivated by this gap, we propose \textbf{F}reeze-and-\textbf{F}use \textbf{S}egmentation (FFSeg), a plug-and-play module for the prompt prediction paradigm. FFSeg keeps the host's geometry VLM frontend and SAM decoder frozen, and trains only two lightweight networks that compose SAM's outputs and revise the composition.
We observe that no single scale is uniformly best for a given query, and the failures of SAM's ambiguity-aware outputs~\cite{kirillov2023sam} do not overlap, so where a small scale under-covers, a large scale covers better, and where a large scale spills over, a small scale handles it better. Committing to a single scale therefore discards evidence already on the image.
Based on this insight, FFSeg contains two modules, \textbf{ScaleFuse} and \textbf{DualLook}.
\textbf{ScaleFuse} soft-fuses SAM's multiple outputs with a TinyUNet~\cite{ronneberger2015u} under question-conditioned Feature-wise Linear Modulation (FiLM)~\cite{perez2018film}, producing a fused confidence map and mask that can trust different scales in different regions.
Since fusion alone can still under-cover thin structures or locally ambiguous boundaries, \textbf{DualLook} takes a second look by having a frozen geometry VLM re-propose prompts on the full image and on a zoomed crop around the fused support, decoded again by SAM.
A SoftFuse head within DualLook then gates the ScaleFuse confidence against the revised full-view and zoom-view masks, absorbing useful corrections without hard-switching to any single branch.
Together, the two modules break the one-mask, one-pass convention, so that every hypothesis SAM offers contributes to the output and the composition is reviewed once before it is returned.

On the EarthReason~\cite{li2025segearthr1} dataset, FFSeg lifts these prompt prediction hosts and surpasses the strongest baseline on both segmentation metrics.
Beyond the training domain, zero-shot transfer on the RRSIS-D~\cite{liu2024rmsin}, RISBench~\cite{dong2024risbench}, and RefSegRS~\cite{yuan2024rrsis} datasets remains competitive without any target-domain fine-tuning.
Whereas other segmentation methods often degrade VQA, FFSeg improves it on RealWorldQA~\cite{xai2024realworldqa}, ChartQA~\cite{masry2022chartqa}, and OCRBench~\cite{liu2024ocrbench}.
These experiments show that a plug-and-play module narrows the key gap of discarding multi-scale SAM hypotheses in the prompt prediction paradigm.

In summary, our contributions are as follows:
\begin{itemize}
\item We propose FFSeg, a plug-and-play framework aimed at recovering the multi-scale evidence that SAM already provides, which composes SAM's hypotheses and revises the composition with a second look.
\item We introduce ScaleFuse, which learns question-conditioned soft fusion over SAM's multiple outputs, so that every scale SAM offers contributes to the final mask.
\item We introduce DualLook, which re-prompts a frozen geometry VLM on full and zoomed views and composes all branches through a gated SoftFuse head.
\item We show that FFSeg consistently lifts prompt prediction hosts on EarthReason, transfers competitively under zero-shot evaluation, and preserves VQA ability.
\end{itemize}

\section{Related work}
\label{sec:related}

\subsection{Vision--language models}
VLMs such as LLaVA~\cite{liu2023llava,liu2024llava15}, InstructBLIP~\cite{dai2023instructblip}, and the Qwen-VL family~\cite{wang2024qwen2vl,bai2025qwen25vl} align images with instruction following and open-ended dialogue.
Their Large Language Model (LLM) backbones~\cite{zheng2023judging,li2023phi15} reappear as language towers in recent reasoning segmenters, and region-level extensions~\cite{zhang2024gpt4roi,guo2024regiongpt} accept boxes or regions of interest toward localized understanding.
In remote sensing, conversational agents~\cite{hu2025rsgpt,kuckreja2024geochat,zhang2024earthgpt,zhan2025skyeyegpt,soni2025earthdial} adapt this recipe to overhead imagery, and benchmarks evaluate VLMs on geospatial tasks~\cite{danish2025geobench}.
These advances make VLMs a natural pixel-grounding frontend, yet their native outputs are text tokens, so accurate masks still need an additional segmentation pathway.

\subsection{Reasoning segmentation}
Referring image segmentation aligns explicit phrases with pixels~\cite{ding2021vlt,yang2022lavt}.
LISA~\cite{lai2024lisa} elevates the setting to reasoning segmentation, asking a model to output a mask from a complex, implicit query and connecting an LLM to a mask decoder via a \texttt{[SEG]} token.
Embedding-as-mask follow-ups include PixelLM~\cite{ren2024pixellm}, GLaMM~\cite{rasheed2024glamm}, GSVA~\cite{xia2024gsva}, PSALM~\cite{zhang2024psalm}, and OMG-LLaVA~\cite{zhang2024omgllava}.
HiMTok~\cite{wang2025himtok} represents masks with hierarchical tokens, while Sa2VA~\cite{yuan2025sa2va} couples LLaVA-style models with SAM2 for dense grounding.
Text-as-mask generation~\cite{lan2025text4seg,lan2026text4seg}, all-mask prediction~\cite{liu2026better}, single-token segmenters~\cite{zhang2026self1e}, open-ended perception~\cite{tang2025ufo}, and click-trajectory agents~\cite{zhu2025segagent} explore alternative output spaces.
Reinforcement Learning (RL)~\cite{shao2024deepseekmath}-driven approaches such as Seg-Zero~\cite{liu2025segzero}, VisionReasoner~\cite{liu2025visionreasoner}, and SAM-R1~\cite{huang2025samr1} further push complex queries with segmentation-oriented rewards.
A complementary route emits geometric prompts for a frozen SAM instead of decoding masks inside the language model.
These lines of work establish that complex language can drive pixel labeling. Our focus is how to better exploit the multi-scale hypotheses that SAM already produces once prompts exist.
PerSAM~\cite{zhang2024persam} and Matcher~\cite{liu2024matcher} also aggregate SAM's multi-scale outputs, but for one-shot segmentation. PerSAM uses global scalar weights over three masks, and Matcher ranks proposals by feature matching. FFSeg instead learns question-conditioned, spatially adaptive soft fusion for RS reasoning prompts, followed by a full-view and zoom-view second look.

\subsection{Reasoning segmentation in remote sensing}
Remote sensing referring segmentation begins with RefSegRS~\cite{yuan2024rrsis} and expands through the RRSIS-D dataset and its RMSIN baseline~\cite{liu2024rmsin} as well as RISBench~\cite{dong2024risbench}, still centered on explicit expressions.
Geospatial pixel reasoning then emerges with EarthReason, SegEarth-R1 and R2~\cite{li2025segearthr1,xin2026segearthr2}. RemoteReasoner~\cite{yao2026remotereasoner} studies unified multi-granularity workflows, and GeoPixel~\cite{shabbir2025geopixel} enables interleaved pixel grounding in high-resolution RS dialogue.
Benchmarks such as VRSBench~\cite{li2024vrsbench} further stress RS image understanding across varied questions.
Parallel work scales SAM-style labeling for RS~\cite{wang2023samrs,chen2024rsprompter}, and recent prompt prediction reasoners~\cite{zhang2026think2seg} exemplify a decoupled design where a VLM proposes structured geometry for a frozen SAM.
FFSeg follows this prompt prediction paradigm and specifically targets multi-scale fusion plus full-view and zoom-view second-look~\cite{wu2024vstar} refinement, which prior RS reasoners largely leave unused.

\begin{figure*}[!htbp]
  \centering
  \includegraphics[width=0.98\textwidth]{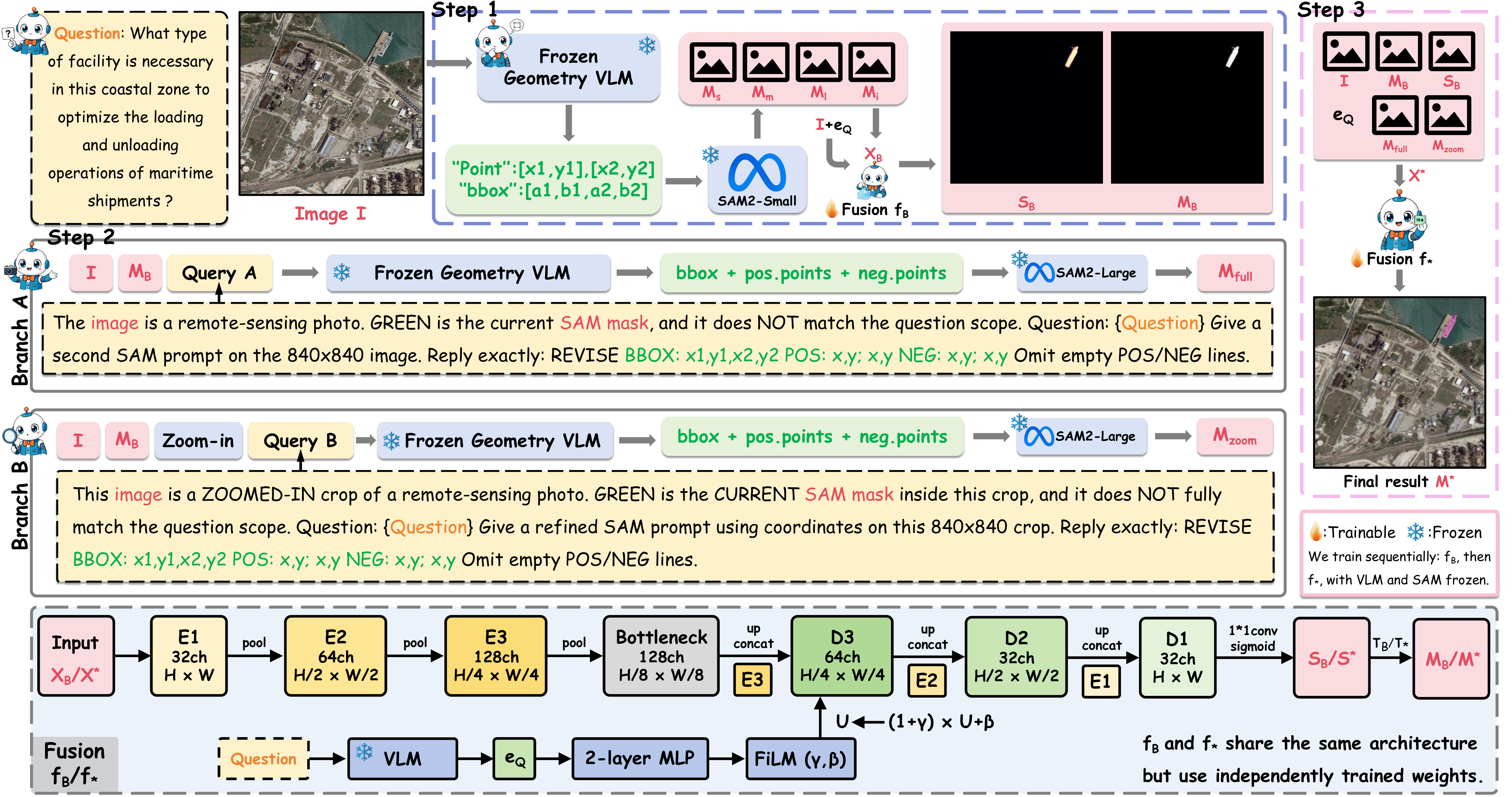}
  \caption{Overview of FFSeg.
  Inference proceeds in three steps:
  \textbf{Step~1} A frozen geometry frontend proposes prompts and SAM2 expands them into multi-scale masks, which ScaleFuse soft-fuses under question conditioning.
  \textbf{Step~2} DualLook revises prompts on the full image and a zoomed crop, decoded again by SAM2.
  \textbf{Step~3} A SoftFuse head within DualLook composes all branches into the final mask.}
  \label{fig:pipeline}
  \end{figure*}

\section{Method}
\label{sec:method}

\subsection{Overview}
\label{sec:overview}

Given an RGB image $\Ib\in\mathbb{R}^{3\times H_0\times W_0}$ of height $H_0$ and width $W_0$, and a free-form question $Q$, FFSeg outputs a binary segmentation mask $\mstar\in\{0,1\}^{H_0\times W_0}$ that marks the pixels satisfying $Q$.
Our framework is illustrated in Fig.~\ref{fig:pipeline}.
We freeze the host's geometry VLM frontend and the SAM2~\cite{ravi2024sam2} decoder, and train two fusion networks on top, $f_B$ for ScaleFuse and $f_\star$ for the SoftFuse head inside DualLook. DualLook also re-prompts the frozen VLM for a second look.
All spatial maps are resized to a square canvas of size $H{\times}W$ with $H{=}W{=}840$. The predicted mask is then mapped back to $H_0{\times}W_0$ by bilinear interpolation for evaluation against the original ground truth resolution.
This freeze-and-fuse design separates semantic prompting from geometric composition, so the frontend decides what to ask SAM, while our modules decide how to combine and revise the resulting masks. Inference proceeds in three steps:

\noindent\textbf{Step~1.} The frozen geometry prompter $\Phi_{\mathrm{geo}}$ supplied by the host turns $(\Ib,Q)$ into box and point prompts, and frozen SAM2~\cite{ravi2024sam2} decodes each prompt into three multimask hypotheses $\Ms,\Mm,\Ml$ plus the single-mask output $\Msin$, merging multiple prompt instances by pixel-wise union. ScaleFuse $\fsf$ soft-fuses $\Ib$ with these maps under a cached question embedding $\eq$ into a confidence $\xb$ and mask $\mb$.

\noindent\textbf{Step~2.} DualLook revisits $\mb$ by having the frozen geometry VLM $\Phi_{\mathrm{geo}}$ re-prompt the full image and a zoomed crop, decoded by SAM2-Large into $\mfull$ and $\mzoom$.

\noindent\textbf{Step~3.} A SoftFuse head $\fstar$ within DualLook composes $\Ib,\mb,\xb,\mfull,\mzoom$ under $\eq$ into the final mask $\mstar$.

\subsection{ScaleFuse}
\label{sec:scalefuse}

Hard picking one scale from $\{\Ms,\Mm,\Ml,\Msin\}$ discards complementary evidence.
In practice, small-scale masks often stop at a salient part of the target, while large-scale masks over-cover and spill onto nearby look-alike surfaces. The single-mask mode is a convenient default but not uniformly best.
ScaleFuse instead learns a question-conditioned soft fusion that can trust different scales in different image regions.
We pack the image and the four masks into the ScaleFuse input tensor:
\begin{equation}
\Eb=\big[\Ib;\,\Ms;\,\Mm;\,\Ml;\,\Msin\big]
\in\mathbb{R}^{7\times H\times W},
\label{eq:eb}
\end{equation}
where $[\cdot;\cdot]$ denotes channel-wise concatenation.
The fusion network $\fsf$ is a compact U-Net whose output head, a $1{\times}1$ convolution, projects the final feature map to a single logit channel that a sigmoid turns into the soft confidence:
\begin{equation}
\xb=\sigma\!\big(\mathrm{conv}_{1\times1}\!\left(\fsf(\Eb,\eq)\right)\big)\in[0,1]^{H\times W},
\label{eq:xsf}
\end{equation}
where $\sigma$ denotes the sigmoid.
Thresholding then gives the binary ScaleFuse mask:
\begin{equation}
\mb=\mathbf{1}\!\big[\xb\ge\tausf\big],
\label{eq:msf}
\end{equation}
where $\mathbf{1}[\cdot]$ denotes the indicator function, and $\tausf$ is selected on validation and set to $0.55$.
ScaleFuse is soft in the sense that it combines the four maps into a continuous confidence $\xb\in[0,1]$ instead of picking a single scale. $\mb$ is only a thresholded version of $\xb$ that gives DualLook a binary overlay to prompt on, while the continuous $\xb$ is kept and fed to SoftFuse in Step~3.
$\fsf$ and the SoftFuse network $\fstar$ share the same architecture and differ only in the base width ($c{=}32$ vs.\ $c{=}48$) and the semantics of their non-RGB input channels.
$\eq$ is the mean-pooled last-layer state of a frozen language tower over the question tokens only, cached per sample and reused by both $\fsf$ and $\fstar$. Visual context instead enters through the image channel, so conditioning stays text-only.

We supervise $\fsf$ with Binary Cross-Entropy (BCE) and soft Dice against the ground truth mask $\mathbf{G}\in\{0,1\}^{H\times W}$.
The network outputs the logits $\boldsymbol{\ell}$ and the probability map $\mathbf{p}$:
\begin{equation}
\boldsymbol{\ell}=\mathrm{conv}_{1\times1}\!\left(\fsf(\Eb,\eq)\right),\qquad
\mathbf{p}=\sigma(\boldsymbol{\ell}).
\label{eq:logits}
\end{equation}
The training loss combines a per-pixel binary cross-entropy $\ell_{\mathrm{BCE}}$ with a soft Dice term:
\begin{equation}
\mathcal{L}
=\ell_{\mathrm{BCE}}(\mathbf{p},\mathbf{G})
+\bigl(1-\mathrm{Dice}(\mathbf{p},\mathbf{G})\bigr),
\label{eq:loss}
\end{equation}
where $\mathcal{L}$ is the ScaleFuse training loss.
The binary cross-entropy is the mean over pixels:
\begin{equation}
\ell_{\mathrm{BCE}}(\mathbf{p},\mathbf{G})
=-\frac{1}{HW}\sum_{i=1}^{HW}\bigl[G_i\log p_i+(1-G_i)\log(1-p_i)\bigr],
\label{eq:bce}
\end{equation}
where $G_i$ and $p_i$ are the $i$-th entries of $\mathbf{G}$ and $\mathbf{p}$.
The Dice term is defined as:
\begin{equation}
\mathrm{Dice}(\mathbf{p},\mathbf{G})
=\frac{2\langle\mathbf{p},\mathbf{G}\rangle+1}{\|\mathbf{p}\|_{1}+\|\mathbf{G}\|_{1}+1},
\label{eq:dice}
\end{equation}
where $\langle\cdot,\cdot\rangle$ is the Frobenius inner product and $\|\cdot\|_{1}$ is the entrywise $\ell_1$ norm. $\mathrm{Dice}(\mathbf{p},\mathbf{G})$ is computed per sample and averaged over the mini-batch.
The same loss is reused later for SoftFuse.

\subsection{DualLook}
\label{sec:duallook}

ScaleFuse produces a fused result, yet a single observation by the VLM is still insufficient, since thin structures and boundaries can remain wrong and one pass has no way to check them.
DualLook therefore takes a second look and composes the revised evidence with SoftFuse.
A frozen geometry VLM $\Phi_{\mathrm{geo}}$ re-proposes SAM prompts under two views, and SAM2-Large decodes the revised geometry.
Let $\mathbf{P}=\Phi_{\mathrm{geo}}(\Ib,Q)$ be the frozen prompt set. The frozen VLM emits structured box and point edits that are appended to $\mathbf{P}$ rather than fully replacing it, which preserves the original geometry while allowing corrective cues.
We write $\Ib\oplus\mb$ for the RGB image with $\mb$ overlaid in green, and $\Phi_{\mathrm{sam}}^{\mathrm{L}}$ for SAM2-Large single-mask decoding.

\paragraph{DualLook-full.}
On the full-image overlay, the frozen VLM proposes an extra prompt instance:
\begin{equation}
\mfull
=\Phi_{\mathrm{sam}}^{\mathrm{L}}\!\big(
\mathbf{P}\,\cup\,\Phi_{\mathrm{geo}}(\Ib\oplus\mb)
\big).
\label{eq:full}
\end{equation}
This path favors layout-consistent corrections when $\mb$ covers only part of the target.

\paragraph{DualLook-zoom.}
Let $\rho{=}0.25$ and $s{=}224$\,px denote the pad ratio and the minimum crop side.
From the axis-aligned bounding box of $\mb$ we take a $\rho$-padded square around its center, enlarge its side to at least $s$, and clamp it into the $H{\times}W$ canvas.
We then crop $\Ib\oplus\mb$ with this square and resize the crop to $840{\times}840$.
The resulting image is denoted $\Ib_{\mathrm{zoom}}$.
If $\mb$ has no support, the square falls back to a centered square of side $H/2$, so the zoom branch is never skipped.
The frozen VLM reads $\Ib_{\mathrm{zoom}}$, giving:
\begin{equation}
\mathbf{P}_{\mathrm{zoom}}=\mathrm{remap}\big(\Phi_{\mathrm{geo}}(\Ib_{\mathrm{zoom}})\big),
\label{eq:pzoom}
\end{equation}
where $\mathrm{remap}(\cdot)$ maps these coordinates linearly onto the full canvas, and their union then gives the zoom mask:
\begin{equation}
\mzoom=\Phi_{\mathrm{sam}}^{\mathrm{L}}\!\big(\mathbf{P}\,\cup\,\mathbf{P}_{\mathrm{zoom}}\big).
\label{eq:zoom}
\end{equation}
This path favors local detail and thin structures that full-image revision may overlook, such as narrow piers or small clearings adjacent to a larger region.
The re-prompts use the overlaid partial mask as additional context.

\paragraph{SoftFuse composition.}
\label{sec:softfuse}
The DualLook masks are complementary but unsafe as replacements, since a revision may fix one failure mode while introducing another.
SoftFuse therefore learns a gated composition instead of selecting a single winner.
It uses a separate copy $\fstar$ of the same fusion architecture as $\fsf$.
We pack the SoftFuse input as:
\begin{equation}
\Estar=\big[\Ib;\,\mb;\,\xb;\,\mfull;\,\mzoom\big]
\in\mathbb{R}^{7\times H\times W}.
\label{eq:estar}
\end{equation}
Again $[\cdot;\cdot]$ denotes channel-wise concatenation.
Including the continuous confidence $\xb$ lets the network trust ScaleFuse where it is certain, and borrow boundaries from DualLook where $\xb$ is ambiguous.
Conditioned on $\eq$, $\fstar$ applies a $1{\times}1$ convolution and sigmoid to produce the soft confidence, then thresholds it into the final mask:
\begin{equation}
\xstar=\sigma\!\big(\mathrm{conv}_{1\times1}\!\left(\fstar(\Estar,\eq)\right)\big)\in[0,1]^{H\times W},
\label{eq:xstar}
\end{equation}
\begin{equation}
\mstar=\mathbf{1}\!\big[\xstar\ge\taustar\big],
\label{eq:mstar}
\end{equation}
with $\taustar$ selected on validation and set to $0.5$.
We train $\fstar$ with Eq.~\eqref{eq:loss} for $16$ epochs after freezing $\fsf$, so SoftFuse always sees stable branch inputs.
At inference, a single SoftFuse forward yields $\xstar$ and then $\mstar$.

\subsection{Training protocol}
\label{sec:train}

FFSeg is trained in stages rather than jointly from scratch.
We first dump multi-scale SAM masks from the frozen frontend and precompute $\eq$.
Then we train $\fsf$ for $12$ epochs, dump $(\xb,\mb)$, and run the frozen geometry VLM to produce $(\mfull,\mzoom)$.
Finally we train $\fstar$.
This $\fsf\rightarrow\fstar$ schedule prevents SoftFuse from chasing a moving target while earlier stages are still unstable.
Each stage consumes fixed dumps from the previous stage, which makes ablations reproducible and keeps training memory modest.
Both fusion nets use AdamW with cosine decay.
Architecture and prompt template details, together with optimizer settings, are provided in the supplementary material.


\begin{figure*}[!htbp]
  \centering
  \includegraphics[width=0.98\textwidth]{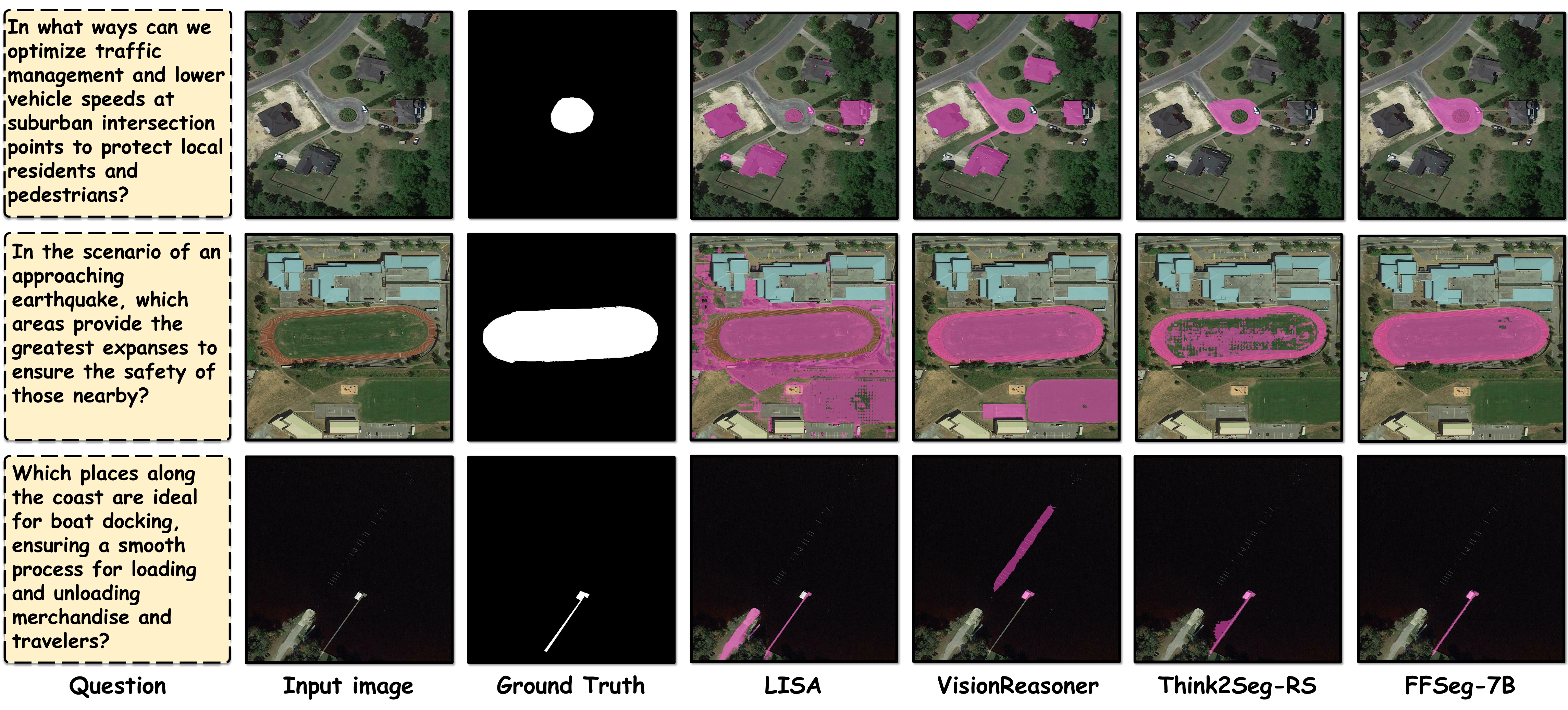}
  \caption{Qualitative comparisons on EarthReason.
  Pink overlays denote segmentation masks.}
  \label{fig:qual}
\end{figure*}

\section{Experiments}
\label{sec:exp}

\subsection{Experimental setup}
\label{sec:setup}

\paragraph{Datasets and metrics.}
Our main benchmark is EarthReason~\cite{li2025segearthr1}, which pairs optical RS images with implicit questions and pixel masks for geospatial reasoning segmentation.
Questions are typically longer and more compositional than classic referring phrases, and ground truth masks often correspond to functional or semantic regions rather than a single tightly cropped instance.
We report gIoU and cIoU on the official validation and test splits.
To probe whether fusion overfits EarthReason-only habits, we further evaluate zero-shot transfer on three referring remote sensing datasets, namely RRSIS-D~\cite{liu2024rmsin}, RISBench~\cite{dong2024risbench}, and RefSegRS~\cite{yuan2024rrsis}, using gIoU, cIoU, and Precision@0.5.
These sets differ in granularity and linguistic style, so they stress whether the learned composition generalizes beyond the training question distribution.
To check whether VQA ability is preserved, we also score RealWorldQA~\cite{xai2024realworldqa}, ChartQA~\cite{masry2022chartqa}, and OCRBench~\cite{liu2024ocrbench} under a unified scorer detailed in the supplementary material.

\paragraph{Implementation.}
We insert FFSeg into prompt prediction methods, namely Seg-Zero~\cite{liu2025segzero}, RemoteReasoner~\cite{yao2026remotereasoner}, VisionReasoner~\cite{liu2025visionreasoner}, and Think2Seg-RS~\cite{zhang2026think2seg}.
FFSeg keeps the host's geometry frontend and SAM decoder frozen and trains only the two small fusion networks.
Each host receives its own pair $(\fsf,\fstar)$, trained separately for that host with no weights shared across hosts.
Unless noted, all ablations in this paper plug FFSeg into Think2Seg-RS-7B~\cite{zhang2026think2seg} and denote this configuration FFSeg-7B.

\begin{table}[!htbp]
  \centering
\caption{EarthReason~\cite{li2025segearthr1} comparison (gIoU and cIoU).
$^\dagger$ denotes training on multiple datasets. All other methods are trained solely on the EarthReason training set.
Best in red and second-best in blue.}
  \label{tab:main}
  \fontsize{8pt}{9.5pt}\selectfont
  \setlength{\tabcolsep}{3pt}
  \begin{tabularx}{\linewidth}{lXCC}
  \toprule
  Method & Backbone & Val & Test \\
  \midrule
  \multicolumn{4}{c}{\textbf{\textit{Other methods}}} \\
  \midrule
  LISA~\cite{lai2024lisa} & Vicuna-7B & 61.04/57.39 & 60.88/59.10 \\
  PixelLM~\cite{ren2024pixellm} & Vicuna-7B & 57.94/57.79 & 60.01/59.22 \\
  PSALM~\cite{zhang2024psalm} & Phi-1.3B & 66.61/62.03 & 68.30/64.61 \\
  SegEarth-R1~\cite{li2025segearthr1} & Phi-1.3B & 68.60/64.13 & 70.75/68.25 \\
  SegEarth-R2~\cite{xin2026segearthr2} & Phi-2.7B & \second{72.30}/68.10 & \second{73.50}/69.50 \\
  Text4Seg++$^\dagger$~\cite{lan2026text4seg} & Qwen2-7B & 71.90/69.80 & 73.00/65.60 \\
  \midrule
  \multicolumn{4}{c}{\textbf{\textit{Prompt prediction methods}}} \\
  \midrule
  Seg-Zero~\cite{liu2025segzero} & Qwen2.5-7B & 67.15/65.41 & 67.89/62.43 \\
  \quad +\,FFSeg & Qwen2.5-7B & 69.31/66.58 & 69.35/64.08 \\
  \midrule
  RemoteReasoner~\cite{yao2026remotereasoner} & Qwen2.5-7B & 69.02/67.80 & 70.96/69.13 \\
  \quad +\,FFSeg & Qwen2.5-7B & 71.04/69.41 & 72.18/71.52 \\
  \midrule
  VisionReasoner~\cite{liu2025visionreasoner} & Qwen2.5-7B & 66.58/67.13 & 67.19/65.41 \\
  \quad +\,FFSeg & Qwen2.5-7B & 68.66/68.97 & 69.54/67.83 \\
  \midrule
  Think2Seg-RS~\cite{zhang2026think2seg} & Qwen2.5-3B & 69.23/71.30 & 70.81/74.21 \\
  \quad +\,FFSeg & Qwen2.5-3B & 71.25/\second{72.93} & 72.09/74.86 \\
  \midrule
  Think2Seg-RS~\cite{zhang2026think2seg} & Qwen2.5-7B & 72.16/72.87 & 73.36/\second{75.60} \\
  \quad +\,FFSeg & Qwen2.5-7B & \best{74.68}/\best{75.26} & \best{75.68}/\best{77.65} \\
  \bottomrule
  \end{tabularx}
\end{table}

\begin{table*}[!htbp]
  \centering
  \caption{Zero-shot evaluation on referring remote sensing datasets.
  Best in red and second-best in blue.}
  \label{tab:other-rs}
  \fontsize{8pt}{9.5pt}\selectfont
  \setlength{\tabcolsep}{3pt}
  \begin{tabularx}{\textwidth}{l*{9}{C}}
  \toprule
  \multirow{2}{*}{Method} &
    \multicolumn{3}{c}{RRSIS-D~\cite{liu2024rmsin}} &
    \multicolumn{3}{c}{RISBench~\cite{dong2024risbench}} &
    \multicolumn{3}{c}{RefSegRS~\cite{yuan2024rrsis}} \\
  \cmidrule(lr){2-4}\cmidrule(lr){5-7}\cmidrule(lr){8-10}
   & gIoU & cIoU & P@0.5 & gIoU & cIoU & P@0.5 & gIoU & cIoU & P@0.5 \\
  \midrule
  \multicolumn{10}{c}{\textbf{\textit{Other methods}}} \\
  \midrule
  LISA~\cite{lai2024lisa} & 22.45 & 25.72 & 22.15 & 11.09 & 12.24 & 8.98 & 1.39 & 2.65 & 0.22 \\
  PixelLM~\cite{ren2024pixellm} & 23.87 & 25.11 & 20.05 & 15.50 & 17.17 & 10.35 & 1.54 & 3.15 & 0.22 \\
  SegEarth-R1~\cite{li2025segearthr1} & 28.57 & 27.05 & 27.90 & 20.16 & 17.34 & 16.02 & 3.58 & 4.60 & 0.65 \\
  SegEarth-R2~\cite{xin2026segearthr2} & 33.79 & 32.06 & 41.58 & 25.19 & 23.90 & 23.67 & 8.77 & 10.62 & 2.04 \\
  \midrule
  \multicolumn{10}{c}{\textbf{\textit{Prompt prediction methods}}} \\
  \midrule
  Seg-Zero~\cite{liu2025segzero} & 44.23 & 45.12 & 45.34 & 41.07 & 34.52 & 44.86 & 12.98 & 12.46 & 5.27 \\
  \quad +\,FFSeg & 45.20 & 45.19 & 46.88 & 43.78 & 36.13 & 45.97 & 14.08 & 13.57 & 6.33 \\
  \midrule
  RemoteReasoner~\cite{yao2026remotereasoner} & 32.83 & 28.25 & 32.43 & 38.55 & 30.12 & 40.18 & 9.01 & 11.37 & 2.15 \\
  \quad +\,FFSeg & 34.62 & 28.65 & 35.09 & 39.21 & 33.18 & 43.97 & 10.28 & 11.45 & 4.50 \\
  \midrule
  VisionReasoner~\cite{liu2025visionreasoner} & 48.02 & 52.19 & \second{51.04} & \second{49.08} & 44.30 & \second{51.29} & 11.09 & 11.57 & 4.62 \\
  \quad +\,FFSeg & \best{50.12} & \best{55.49} & \best{53.37} & \best{50.19} & \best{44.97} & \best{53.05} & 13.02 & 12.88 & 6.76 \\
  \midrule
  Think2Seg-RS-3B~\cite{zhang2026think2seg} & 42.21 & 47.21 & 42.92 & 38.44 & 34.84 & 37.11 & 14.64 & 16.63 & 5.92 \\
  \quad +\,FFSeg & 45.89 & 49.72 & 43.96 & 40.56 & 37.05 & 40.67 & \second{15.98} & \second{17.85} & \second{7.09} \\
  \midrule
  Think2Seg-RS-7B~\cite{zhang2026think2seg} & 46.40 & 53.07 & 49.01 & 45.28 & 43.99 & 46.15 & 15.13 & 17.82 & 6.32 \\
  \quad +\,FFSeg & \second{48.31} & \second{54.98} & 49.22 & 46.01 & \second{44.57} & 46.95 & \best{16.28} & \best{18.32} & \best{7.37} \\
  \bottomrule
  \end{tabularx}
\end{table*}

\subsection{Results analysis}
\label{sec:results}

\paragraph{Reasoning segmentation on EarthReason.}
\label{sec:earthreason}
Tab.~\ref{tab:main} compares FFSeg with reasoning-segmentation and RS-specific systems.
FFSeg improves all five prompt prediction hosts, and FFSeg attached to Think2Seg-RS-7B is our best configuration.
It also beats SegEarth-R2, the strongest baseline outside that family, by $2.18\%$ gIoU and $8.15\%$ cIoU on test, the larger cIoU margin showing FFSeg keeps its advantage on large targets.
Fig.~\ref{fig:qual} compares three cases.
On the top row, the traffic-calming query asks for the circular island, where LISA and VisionReasoner segment nearby buildings, Think2Seg-RS misses the island interior, and FFSeg-7B covers it completely.
On the middle row, the earthquake-refuge query points to the playground, where LISA and VisionReasoner segment buildings outside the field, Think2Seg-RS covers the playground incompletely, and FFSeg-7B segments it completely.
On the bottom row, the coastal docking query asks for a loading pier, where FFSeg-7B follows the thin pier most accurately, while the baselines either attach shoreline clutter or miss the elongated span.
More results are in the supplementary material.

\begin{table}[!htbp]
  \centering
  \caption{VQA comparison.
  In each block, the first row is the VLM backbone and the next a reasoning segmentation method on it.}
  \label{tab:vqa}
  \fontsize{8pt}{9.5pt}\selectfont
  \setlength{\tabcolsep}{2.5pt}
  \begin{tabularx}{\linewidth}{@{}lCCC@{}}
  \toprule
  Model & RWQA~\cite{xai2024realworldqa} & Chart~\cite{masry2022chartqa} & OCR~\cite{liu2024ocrbench} \\
  \midrule
  Qwen2.5-VL-7B~\cite{bai2025qwen25vl} & 69.54 & 80.68 & 86.60 \\
  FFSeg-7B & 69.57\,\vqaup{0.03} & 81.80\,\vqaup{1.12} & 86.80\,\vqaup{0.20} \\
  \midrule
  LLaVA-1.5-7B~\cite{liu2024llava15} & 55.69 & 19.04 & 32.20 \\
  Text4Seg~\cite{lan2025text4seg} & 54.12\,\vqadn{$-$1.57} & 17.60\,\vqadn{$-$1.44} & 29.20\,\vqadn{$-$3.00} \\
  \midrule
  LLaVA-v1.1-7B~\cite{liu2023llava} & 55.82 & 14.44 & 14.80 \\
  LISA~\cite{lai2024lisa} & 60.92\,\vqaup{5.10} & 8.68\,\vqadn{$-$5.76} & 9.20\,\vqadn{$-$5.60} \\
  \bottomrule
  \end{tabularx}
  \end{table}

\paragraph{Zero-shot transfer on referring remote sensing datasets.}
\label{sec:other-rs}
Tab.~\ref{tab:other-rs} reports zero-shot transfer on RRSIS-D~\cite{liu2024rmsin}, RISBench~\cite{dong2024risbench}, and RefSegRS~\cite{yuan2024rrsis} without any target-domain fine-tuning.
FFSeg lifts all five hosts on every metric of all three datasets.
On RRSIS-D and RISBench, FFSeg attached to VisionReasoner is the best entry, improving gIoU by $2.10\%$ and $1.11\%$ and cIoU by $3.30\%$ and $0.67\%$ over VisionReasoner alone.
It also exceeds SegEarth-R2, the strongest method outside the prompt prediction family, by $16.33\%$ gIoU and $23.43\%$ cIoU on RRSIS-D and by $25.00\%$ and $21.07\%$ on RISBench.
Without any target-domain training, FFSeg already generalizes to referring remote sensing scenes it has never seen.
Qualitative comparisons are in the supplementary material.

\begin{figure}[!htbp]
  \centering
  \includegraphics[width=1.0\linewidth,height=0.5\textheight,keepaspectratio]{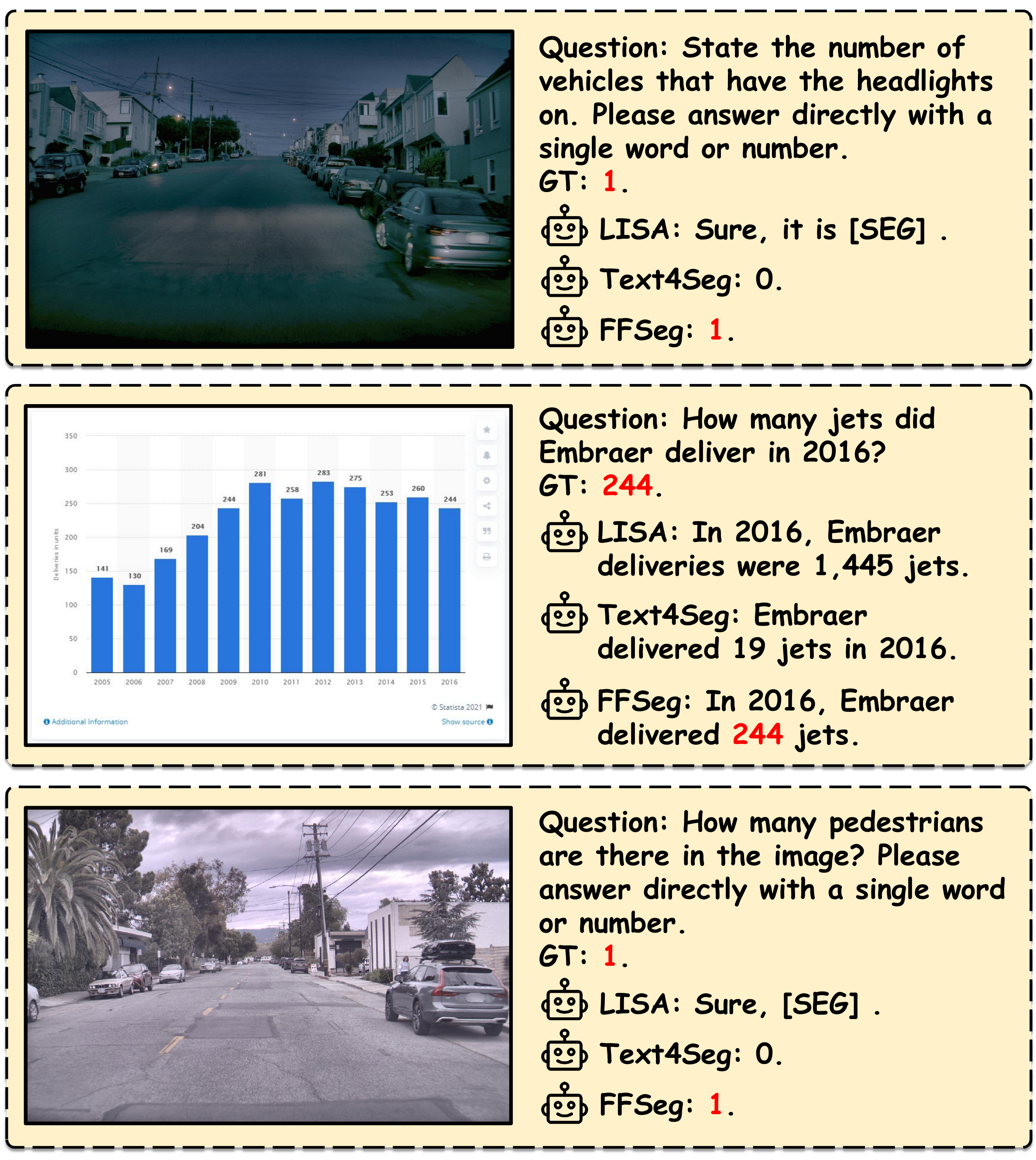}
  \caption{Qualitative VQA examples on RealWorldQA~\cite{xai2024realworldqa} and ChartQA~\cite{masry2022chartqa}.
  FFSeg-7B stays closest to the Ground Truth (GT).}
  \label{fig:vqa}
\end{figure}

\begin{figure*}[!htbp]
  \centering
  \includegraphics[width=1.0\textwidth]{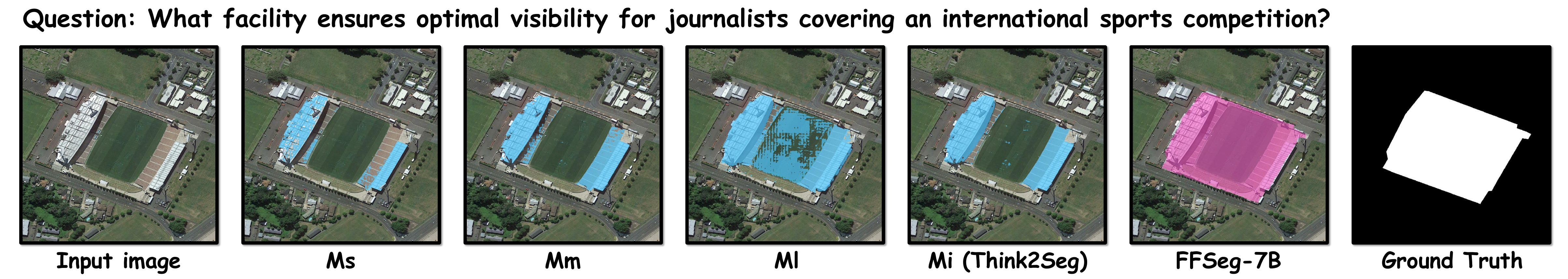}
  \caption{Ablation visualization.
  Pink and blue overlays denote segmentation masks.}
  \label{fig:ablation-vis}
\end{figure*}

\paragraph{VQA performance.}
\label{sec:vqa}
Tab.~\ref{tab:vqa} compares each reasoning segmentation method with its own backbone on the same VQA benchmarks.
Relative to Qwen2.5-VL-7B, FFSeg-7B improves RealWorldQA~\cite{xai2024realworldqa} by $0.03\%$, ChartQA~\cite{masry2022chartqa} by $1.12\%$, and OCRBench~\cite{liu2024ocrbench} by $0.20\%$, matching the host Think2Seg-RS-7B. Text4Seg and LISA instead show larger ChartQA and OCRBench drops after fine-tuning their backbones.
Fig.~\ref{fig:vqa} shows the same pattern, where LISA often emits \texttt{[SEG]} tokens instead of an answer and Text4Seg can miscount, while FFSeg-7B stays close to the GT.
These results support the prompt prediction paradigm, where segmentation accuracy can rise while general VQA is retained and slightly improved, rather than rewiring the language backbone and thereby sacrificing VQA ability.

\begin{table}[!htbp]
  \centering
  \caption{Ablation on the EarthReason test set.}
  \label{tab:ablate}
  \fontsize{8pt}{9.5pt}\selectfont
  \setlength{\tabcolsep}{3.5pt}
  \begin{tabularx}{\linewidth}{@{}Xcccc@{}}
  \toprule
  Variant & gIoU & cIoU & $\Delta$gIoU & $\Delta$cIoU \\
  \midrule
  \multicolumn{5}{l}{\textbf{\textit{Module level}}} \\
  \midrule
  Baseline ($\Msin$) & 73.36 & 75.60 & --- & --- \\
  $+\,$ScaleFuse ($\mb$) & 74.61 & 76.18 & $+1.25$ & $+0.58$ \\
  $+\,$ScaleFuse and DualLook ($\mstar$) & 75.68 & 77.65 & $+2.32$ & $+2.05$ \\
  \midrule
  \multicolumn{5}{l}{\textbf{\textit{ScaleFuse}}} \\
  \midrule
  ScaleFuse full ($\mb$) & 74.61 & 76.18 & --- & --- \\
  w/o question embedding ($\eq$) & 74.18 & 75.80 & $-0.43$ & $-0.38$ \\
  w/o RGB image ($\Ib$) & 74.35 & 75.83 & $-0.26$ & $-0.35$ \\
  \midrule
  \multicolumn{5}{l}{\textbf{\textit{DualLook}}} \\
  \midrule
  FFSeg-7B full ($\mstar$) & 75.68 & 77.65 & --- & --- \\
  w/o question embedding ($\eq$) & 75.32 & 77.49 & $-0.36$ & $-0.16$ \\
  w/o RGB image ($\Ib$) & 75.24 & 77.45 & $-0.44$ & $-0.20$ \\
  w/o ScaleFuse confidence ($\xb$) & 74.87 & 76.71 & $-0.81$ & $-0.94$ \\
  \bottomrule
  \end{tabularx}
\end{table}

\subsection{Ablation studies}
\label{sec:ablate}

\paragraph{Module analysis.}
Tab.~\ref{tab:ablate} isolates each stage.
ScaleFuse lifts the frozen host from $73.36\%$ to $74.61\%$ gIoU, and DualLook reaches $75.68\%$ gIoU and $77.65\%$ cIoU, so the two learned fusions carry the whole gain.
Inside ScaleFuse, dropping the question embedding or the RGB image costs under half a point, so both contribute.
DualLook shows the same pattern, and dropping the ScaleFuse confidence $\xb$ costs $0.81\%$ gIoU and $0.94\%$ cIoU, its largest single drop, since $\xb$ is the only channel that says where the ScaleFuse prior is reliable.
Fig.~\ref{fig:ablation-vis} shows this on a stadium queried as the facility that gives journalists a clear view of an international match, where $\Ms$, $\Mm$, and $\Msin$ cover only the two long grandstands, $\Ml$ also reaches into the pitch but leaves the interior incomplete, and FFSeg-7B recovers both the stands and the field.

\begin{figure}[!htbp]
  \centering
  \includegraphics[width=1.0\linewidth]{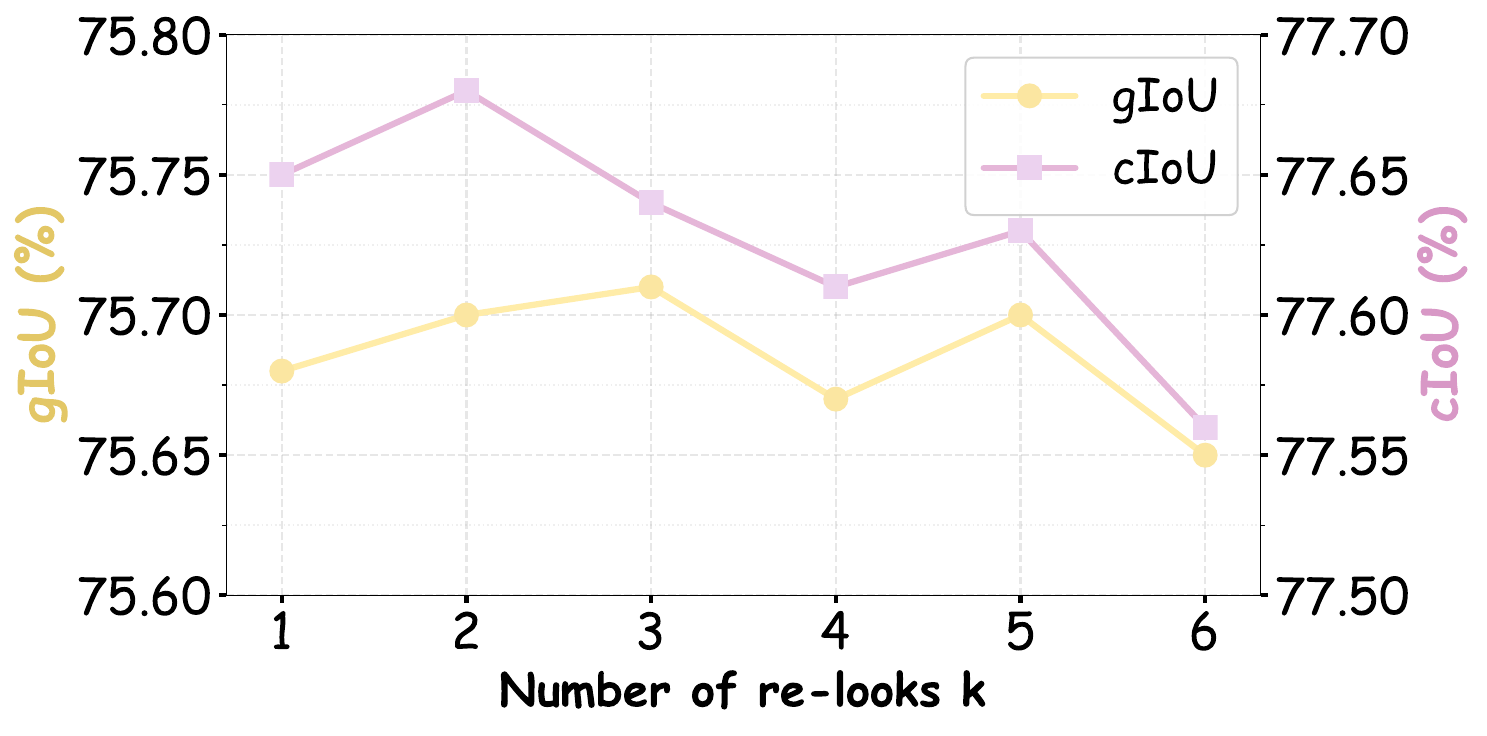}
  \caption{Number of re-looks on EarthReason test.}
  \label{fig:relook}
\end{figure}

\paragraph{Number of re-looks.}
DualLook can be applied repeatedly, where a further round treats $\mstar$ as the new $\mb$ and re-runs the frozen VLM on the full view and the zoom crop.
Fig.~\ref{fig:relook} compares $k{=}1$, our FFSeg-7B setting, with five further rounds.
Across all six settings the accuracy stays stable, with gIoU within $0.06\%$ and cIoU within $0.12\%$, while each extra round adds one more full-view and one more zoom-view call to the frozen VLM, together with their SAM2-Large decodes.
We therefore use a single re-look. More ablations are in the supplementary material.

\begin{table}[!t]
  \centering
  \caption{Computational cost on EarthReason test. Params are the total number of parameters and latency is the average inference time per image.}
  \label{tab:cost}
  \small
  \begin{tabularx}{\linewidth}{@{}lCCC@{}}
  \toprule
  Method & Params (B) & FLOPs (T) & Latency (s) \\
  \midrule
  Think2Seg-RS-7B & 8.34 & 26.6 & 5.3 \\
  \quad +\,FFSeg & 8.56 & 70.5 & 6.2 \\
  \midrule
  VisionReasoner-7B & 10.01 & 26.9 & 5.4 \\
  \quad +\,FFSeg & 10.06 & 70.8 & 6.1 \\
  \bottomrule
  \end{tabularx}
\end{table}

\paragraph{Efficiency.}
FFSeg trains only two lightweight fusion networks. VisionReasoner already has SAM-Large and grows from 10.01B to 10.06B as in Tab.~\ref{tab:cost}, while Think2Seg-RS adds it and grows from 8.34B to 8.56B. Extra FLOPs come from two VLM re-prompts. Latency grows only marginally.

\section{Conclusion}
\label{sec:concl}

In this work, we introduced FFSeg, a plug-and-play module that turns a host reasoner's prompt predictions into a final mask while leaving both the language frontend and SAM untouched.
Instead of committing to one scale, ScaleFuse learns where each of SAM's multi-scale outputs can be trusted for the given question.
DualLook then looks again, zooming into the fused support and re-prompting the geometry VLM, so small or partially covered targets that a single pass misses can still be recovered.
FFSeg lifts prompt prediction hosts on EarthReason, stays competitive in zero-shot transfer, and keeps VQA ability intact.
We hope this work contributes a practical step toward mask composition in geospatial reasoning.

\section*{LLM Usage Statement}
For writing and editing, LLMs were used at the Assist level to polish grammar, clarity, and wording of the English text.
For code and implementation, LLMs were used at the Assist level to tidy and refine the code.
For figures, AI tools were used at the Generate level only to create a robot graphic element.
LLMs and AI tools were not used for related work or citations, experiment design, execution, or result analysis, data preparation or annotation, or the generation of research ideas, hypotheses, claims, or conclusions.
The authors take full responsibility for all submitted content.

{
    \small
    \bibliographystyle{ieeenat_number}
    \bibliography{main}
}

\end{document}